\pdfoutput=1
\documentclass[letterpaper, 10 pt, conference]{ieeeconf}
\IEEEoverridecommandlockouts
\newif\ifanonymous
\ifdefined\ralsubmission\anonymoustrue\else\anonymousfalse\fi
\newcommand{\robotname}{\ifanonymous Robot~X\else Asimov~1\fi}

\usepackage{cite}
\usepackage{amsmath,amssymb,amsfonts}
\usepackage{graphicx}
\usepackage{float}
\usepackage{placeins}
\usepackage[percent]{overpic}
\usepackage{textcomp}
\usepackage{xcolor}
\usepackage{booktabs}
\usepackage{multirow}
\usepackage{array}
\usepackage{bm}
\usepackage{siunitx}
\let\labelindent\relax
\usepackage{enumitem}
\usepackage{hyperref}
\AtBeginDocument{\let\origref\ref\renewcommand{\ref}[1]{\mbox{\origref{#1}}}}
\newcommand{\tightpar}{\looseness=-1}
\usepackage{flushend}
\usepackage{capt-of}

\graphicspath{{assets/}}

\hypersetup{
  colorlinks=true,
  linkcolor=black,
  citecolor=black,
  urlcolor=blue
}

\setlist[itemize]{leftmargin=*,nosep}
\setlist[enumerate]{leftmargin=*,nosep}

\newcommand{\tighteqskip}{%
  \setlength{\abovedisplayskip}{6pt plus 2pt}%
  \setlength{\belowdisplayskip}{6pt plus 2pt}%
  \setlength{\abovedisplayshortskip}{3pt plus 1pt}%
  \setlength{\belowdisplayshortskip}{4pt plus 1pt}}
\begin{document}

\title{\LARGE \bf What Matters for Sim-to-Real Locomotion\\
on Your Newly Built Humanoid}

\newcommand{\paperauthors}{%
\authorblockN{Ariel Bowen Hu, Ishneet Sukhvinder Singh,
Jasshan Kumeresh, Zhi Yoong Lim,\\
Alejandro Elias Garcia, Jia Qi Yip, and Selim Arguel}
\authorblockA{\textbf{Menlo Research}}}
\ifanonymous
\author{\authorblockN{\phantom{Anonymous}\\\phantom{Anonymous}}
\authorblockA{\phantom{Anonymous}}}
\else
\author{\paperauthors}
\fi
\makeatletter
\let\asimov@maketitle\@maketitle
\renewcommand{\@maketitle}{\asimov@maketitle
  \begin{center}
    \setcounter{figure}{0}%
    \includegraphics[width=\textwidth]{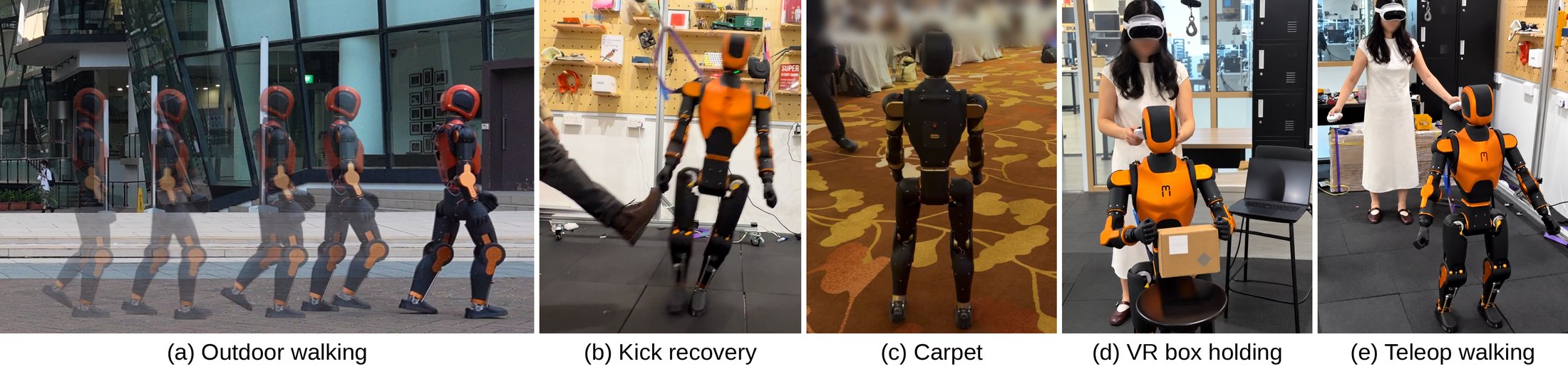}
    \captionof{figure}{Learned locomotion policies deployed on \robotname{}:
    (a)~outdoor forward walking at a commanded \SI{0.8}{m/s}, (b)~recovery from a side kick, (c)~walking on
    soft carpet, and VR upper-body teleoperation while (d)~holding a box and
    (e)~walking.}
    \label{fig:teaser}
  \end{center}\vspace{-6pt}}
\makeatother
\maketitle
\thispagestyle{empty}
\pagestyle{empty}
\ifanonymous\else
{\let\thefootnote\relax\footnotetext{This work has been submitted to the
IEEE for possible publication. Copyright may be transferred without
notice, after which this version may no longer be accessible.}}
\fi

\begin{abstract}
Humanoid locomotion policies trained with reinforcement learning in
simulation are increasingly deployed on real robots, supported by
sim-to-real techniques such as domain randomization and actuator
modeling.
Most such deployments use commercial humanoids that ship with firmware
and reference training code, so the interface and training choices that
decide transfer are already made.
On new humanoids, these choices must be made from scratch, yet how to
make them is rarely documented.
We address this on \robotname{}, an open-source humanoid
for which we build the firmware and training pipeline ourselves.
We describe how each choice is made and matched to simulation, and
identify which mismatches must be modeled explicitly rather than
randomized.
With these layers matched, a single policy transfers to three independently
assembled units without per-robot tuning, achieving omnidirectional
walking that withstands kicks and remains stable on four floor
surfaces.
\ifanonymous
The training code will be released upon acceptance.
\else
We release our training code at
\url{https://github.com/menloresearch/cyclotron}.
\fi
\end{abstract}


\section{Introduction}

Reinforcement learning in simulation has become the standard approach
to humanoid locomotion, and learned policies are now regularly deployed
on hardware~\cite{radosavovic2024realworld,gu2024humanoidgym,he2025asap}.
Their success depends on how closely the simulator reproduces the real
robot, and the difference is known as the sim-to-real gap. Established solutions
narrow this gap by randomizing physical parameters during
training~\cite{peng2018dynamicsrandomization}, identifying the
system~\cite{yu2019bipedtransfer}, or learning actuator and residual
dynamics models from real data~\cite{hwangbo2019agile,he2025asap}.
These methods, however, assume that the robot--simulator interface
itself is correct. Most of these results are obtained on commercial
platforms such as Unitree H1/G1 and Booster T1, whose firmware, SDK,
and reference training code already define a large part of that
interface~\cite{unitree2026rlgym,wang2025boostergym}. Sensor frames and
communication timing are fixed by the vendor, and low-level mechanical
mappings, such as the transmission of parallel-linkage joints, are
handled inside firmware that is not exposed to the user. Previous sim-to-real
works on these robots therefore rarely report these choices, even
though they affect whether a policy transfers, which makes their
recipes hard to reproduce on other hardware.

On new humanoid hardware, these choices must instead be made from
scratch and matched to the simulator. Open humanoids show that this is
achievable~\cite{liao2024berkeley,chi2025berkeleylite,shi2025toddlerbot,
xia2025duke}, but less is documented about which of these choices actually determine transfer, which
can be absorbed by randomization, and which fail on hardware
when overlooked.

We study this question on \robotname{}, an open-source, \SI{1.23}{m},
approximately \SI{35}{kg} humanoid whose low-level software exposes raw
motor commands with independent embedded PD loops and no
manufacturer-provided joint-level control. Bringing up a velocity-commanded locomotion policy on this
robot required us to make each of these choices ourselves, and we
report the hardware observation behind each one. The
contributions are:
\begin{itemize}
    \item A from-scratch sim-to-real case study on open humanoid
    hardware that makes explicit the choices a commercial platform
    usually makes for its users, in the mechanical interface,
    communication timing, and training, and describes how each is made
    and matched to simulation.
    \item An analysis of how the parallel-ankle transmission couples the
    gains of independent motor PD loops, how to match this in the
    simulated actuator model, and how strongly it affects sim-to-real
    transfer.
    \item Hardware evaluation of a single policy that transfers without
    per-robot tuning to three independently assembled units\ifanonymous\else{}
    and has since run on further community-built units\fi. In our evaluation of real
    deployment, the policy reproduces the velocity responses seen in
    simulation and is robust to kicks and different floor surfaces.
\end{itemize}

\section{Related Work}

\subsection{Sim-to-Real Modeling and Deployment}
Existing approaches to the sim-to-real gap in humanoid locomotion fall
into three types: (i)~\textit{system identification} measures parameters
of the real robot, such as actuator constants, friction, and latency,
and uses them in the simulator~\cite{yu2019bipedtransfer,wang2025boostergym};
(ii)~\textit{domain randomization} trains the policy over a range of
physical parameters, sensor noise, delays, and external perturbations so
that it is robust to the remaining
mismatch~\cite{gu2024humanoidgym,wang2025boostergym}; and
(iii)~\textit{learned corrections} capture the mismatch from real-robot
data, as in delta-action models that adjust the simulator before the
policy is fine-tuned~\cite{he2025asap}.

For humanoids, these methods have mostly been developed and evaluated
on commercial platforms, such as ExBody on H1, ASAP on G1, and Booster
Gym on T1~\cite{cheng2024exbody,he2025asap,wang2025boostergym}, whose
public workflows~\cite{unitree2026rlgym,wang2025boostergym} start from an
SDK and reference training code that already settle the interface. Open-source humanoid
platforms, including Berkeley Humanoid, ToddlerBot, the Duke Humanoid,
and RoboParty
Origin~\cite{liao2024berkeley,shi2025toddlerbot,xia2025duke,roboparty2026origin},
document their hardware and learning pipelines but not which choices
determined transfer.

As a starting point, we combine system identification with domain
randomization rather than learned corrections, which require real
rollouts from a policy that already transfers.

\subsection{Parallel-Linkage Ankles}
\label{subsec:rw_ankle}
Many recent humanoids drive the ankle joints with a two-degree-of-freedom
parallel linkage~\cite{cervettini2025ankle,esser2021rh5,zhang2025lips},
in which two motors near the knee drive the foot through two rods.
This design lets both motors drive both ankle pitch and roll, and the
linkage geometry gives pitch a larger lever arm than roll, so the
motors provide more torque in pitch, the axis that is loaded most in
humanoid locomotion. Mounting the motors near the knee also reduces
distal leg inertia~\cite{cervettini2025ankle,esser2021rh5}.

However, the closed loop is difficult to simulate. URDF cannot
represent it, as it only describes kinematic trees. MJCF and USD can,
but only by adding a loop-closing constraint to a tree: MuJoCo solves
this equality constraint softly, leaving a residual
violation~\cite{mujocodocs}, and Isaac Sim solves the loop-closing joint
outside the articulation at lower priority, so that error accumulates
there~\cite{isaacsimclosedloop,zhang2025lips}.

Hence most pipelines train with serial virtual pitch and roll joints and
implement the transmission in the low-level controller for real
deployment~\cite{unitree2026rlgym,zhang2025lips}, which leaves open
which gains the motors should use. Some compute the joint-space PD
torques on the host and send the mapped torques to the motors as
feedforward torques, bypassing the motors' internal PD
loops~\cite{wang2025boostergym,zhang2025lips,zhang2025hopping}. This
reproduces the simulated joint gains but moves the feedback loop off the
motor drivers, so the torques are updated only at the host I/O rate
rather than in the much faster embedded PD loops. Lutz et al. map the
targets through the exact nonlinear transmission and transfer the
simulated gains to the motors, updating both at
\SI{100}{Hz}~\cite{lutz2025parallel}, and simulator-side dynamics normalization (S3N) models the armature
and damping of the linkage correctly in simulation~\cite{hong2026s3n}.
We instead model the pose-dependent joint impedance in simulation, so
that fixed motor PD gains can be set in the firmware, avoiding both the
host I/O rate limit and per-cycle gain updates.
\section{Method}
\label{sec:method}

\robotname{} has 25 actuated joints: six per leg, one in the waist, five
per arm, and two in the neck. Each joint's motor driver runs its own
embedded PD loop, and a torso Motion Control Board (MCB) sends joint position targets to the
drivers over CAN at \SI{200}{Hz}.
We group our choices into three parts.
Sec.~\ref{subsec:hardware} covers the mechanical interface, including
the parallel ankle transmission, joint zeroing, and IMU mounting.
Sec.~\ref{subsec:comm} covers communication and timing, and
Sec.~\ref{subsec:simulation_training} covers training with domain
randomization.

\subsection{Mechanical Interface}
\label{subsec:hardware}
Simulation assumes that the robot's mechanics match its URDF. Some
mechanical properties, such as the closed-loop ankle linkage, cannot be
represented in the URDF and therefore lack a meaningful randomization
range, and others, such as joint zeros and the IMU mount, must remain
consistent over long-term use. We therefore match these properties
directly, as described below.

\subsubsection{Parallel ankle transmission}
\label{subsec:ankle}
\tightpar
Because the closed ankle loop is difficult to simulate
(Sec.~\ref{subsec:rw_ankle}), we train with serial virtual pitch and
roll joints and match them to the firmware deployment in two respects: joint angles and PD impedance.

\begin{figure}[H]
    \centering
    \begin{minipage}{\columnwidth}
        \centering
        \includegraphics[width=\linewidth]{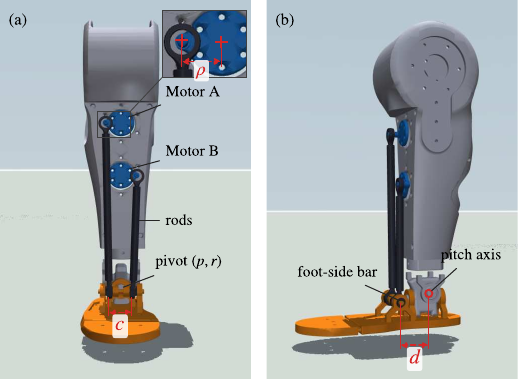}
        \caption{Parallel ankle linkage, (a)~front and (b)~side view. Motors A and B drive cranks of
        radius $\rho$, and the rods attach to the ends of a foot-side bar of
        length $c$, offset $d$ behind the pitch axis.}
        \label{fig:ankle_mechanism}
    \end{minipage}
\end{figure}

\textit{Geometric mapping.} In \robotname{}, Motors A and B drive
separate crank--rod branches between the shank and foot
(Fig.~\ref{fig:ankle_mechanism}). The linkage has two degrees of
freedom and a fixed geometry, so the virtual joint angles used in
simulation, $q_j=[p,r]^{\mathsf T}$, and the motor angles,
$q_m=[q_A,q_B]^{\mathsf T}$, determine each other through a fixed
geometric mapping $q_m=g(q_j)$. At deployment, the firmware maps the
policy's joint targets to motor commands with $g$, and the measured
motor angles back to joint angles with $g^{-1}$ for the policy's
observation. Near the upright pose, $g$ is approximately linear,
$q_m\approx T_0\,q_j$ with
\tighteqskip
\begin{equation}
T_0=\begin{bmatrix}
\kappa_p&-\kappa_r\\
-\kappa_p&-\kappa_r
\end{bmatrix},
\label{eq:ankle_nominal_transmission}
\end{equation}
where $\kappa_p=d/\rho\approx2.02$ and $\kappa_r=c/(2\rho)\approx0.80$,
$\rho$ is the crank radius, $c$ the length of the foot-side bar, and $d$
its offset from the pitch axis.

Away from this pose, $g$ is nonlinear. From joint to motor, it follows
directly from the rod geometry. From motor to joint, each motor angle
depends on both pitch and roll, so we solve for the joint angles with
Newton's method, $x_{n+1}=x_n-J(x_n)^{-1}\bigl(g(x_n)-q_m\bigr)$,
starting from the linear estimate $T_0^{-1}q_m$, where
$J=\partial g/\partial q_j$ is the linkage Jacobian ($J=T_0$ at the
upright pose). We precompute both maps offline on a \SI{0.01}{rad}
grid and store them as lookup tables, so no iteration runs online.

\textit{Impedance mapping.} We keep the PD loops on the motor drivers.
Closing them on the host and sending feedforward torques
(Sec.~\ref{subsec:rw_ankle}) would instead limit the loop to the
\SI{200}{Hz} host I/O rate and its latency (Sec.~\ref{subsubsec:timing}),
and a delayed or dropped packet would leave a stale torque on the motor. By the principle of virtual work between joint and motor space,
$\tau_j^{\mathsf T}\delta q_j=\tau_m^{\mathsf T}\delta q_m$ with
$\delta q_m=J\,\delta q_j$, so the joint and motor torques are related
by $\tau_j=J^{\mathsf T}\tau_m$. For a given joint-space gain
$K_j=\operatorname{diag}(k_p,k_r)$, the equivalent motor gain is therefore
$K_m=J^{-\mathsf T}K_jJ^{-1}$, which at the upright pose is
\tighteqskip
\begin{equation}
K_m=\frac{1}{4}\begin{bmatrix}
\frac{k_p}{\kappa_p^2}+\frac{k_r}{\kappa_r^2}&\frac{k_r}{\kappa_r^2}-\frac{k_p}{\kappa_p^2}\\[3pt]
\frac{k_r}{\kappa_r^2}-\frac{k_p}{\kappa_p^2}&\frac{k_p}{\kappa_p^2}+\frac{k_r}{\kappa_r^2}
\end{bmatrix}
\label{eq:ankle_realizable_gains}
\end{equation}
Its off-diagonal terms would make each
motor's torque depend on the other motor's error, which independent
loops cannot produce. They vanish only when
\tighteqskip
\begin{equation}
k_p/k_r=(\kappa_p/\kappa_r)^2\approx6.38,
\label{eq:ankle_decoupling_condition}
\end{equation}
in which case $k_A=k_B=k_p/(2\kappa_p^2)$.

Away from the upright pose, the motor gains that reproduce a fixed
$K_j$ vary with $J$ and are no longer diagonal, so keeping $K_j$ fixed
would require per-cycle gain updates in the firmware and would couple
pitch and roll. To avoid these, we keep the firmware's motor gains fixed
at $k_A=k_B=\SI{27.5}{\newton\meter\per\radian}$ and
\SI{1.25}{\newton\meter\second\per\radian}. Equal gains keep pitch and
roll nearly decoupled. Instead in simulation we model the pose-dependent
joint impedance $K_j=J^{\mathsf T}K_mJ$ that these gains produce. In
training we map the motors' rotor inertia $a$ through the linkage at the upright pose, giving the virtual joints
the armature $2a\kappa_p^2$ and $2a\kappa_r^2$, as also modeled in
S3N~\cite{hong2026s3n}.

\subsubsection{Repeatable joint zeroing}
Because a joint-zero offset biases that joint's position observation
relative to simulation, we reference each joint to a geometric contact.
Some joints are zeroed against a
mechanical stop (e.g., hip pitch), and others against contact between
adjacent links (e.g., knee). For each joint, we record the offset
between this contact position and the joint's zero in the URDF and
store it in the motor firmware, so that the reported joint angles share
the simulation model's zero reference. Residual zeroing error is
covered in training by the $\pm0.02$~rad joint-zero randomization
(Table~\ref{tab:asimov_amp_noise_dr}).

\subsubsection{IMU placement and frame}
\label{subsubsec:imu}
The IMU provides the torso orientation and angular velocity that the
policy relies on for balance, and it is highly sensitive to mounting
misalignment and mechanical shocks. We therefore mount a six-axis
LSM6DSV IMU~\cite{stlsm6dsv} on the underside of the MCB, which slides
into guide rails inside the torso that support it from above and below
so that the IMU cannot shift\ifanonymous\else~\cite{menlo2026electricaldesign}\fi. The
torso enclosure also shields it from direct impacts. In simulation,
locomotion setups commonly take IMU observations from the
articulation's root link, usually the pelvis~\cite{isaaclab}. Because
the IMU of \robotname{} sits above the waist yaw joint, we instead read them
on the torso link, so that waist rotation does not introduce an
angular-velocity mismatch between simulation and hardware.

\subsection{Communication and Timing}
\label{subsec:comm}
Communication determines when the policy's commands reach the motors
and when their feedback reaches the policy, so a mismatch in timing
changes the closed-loop dynamics the policy experiences. We therefore select the bus for bounded timing,
measure the actuation delay, and set the simulated delay from it.

\subsubsection{CAN interface selection}
\label{subsubsec:can}
The MCB runs the policy and motor I/O in a time-critical process under
\texttt{PREEMPT\_RT} Linux~\cite{reghenzani2019preemptrt} on an isolated core.
A common low-cost way to connect to CAN motors is through USB--CAN
adapters~\cite{chi2025berkeleylite}. However, USB transfers are
scheduled by the host in fixed frames, which adds variable latency, and
not all adapters have native Linux drivers.

Native SoC CAN avoids this extra link, but the Rockchip CAN controller
of our compute module has documented
errata~\cite{kleinebudde2024rockchip,lu2026rk3588can}, which also
appeared as communication faults on our board during commissioning.

\tightpar
We therefore use an MCP2518FD SPI--CAN
controller on the MCB, which has a mainline Linux driver, requires no
additional microcontroller, and supports CRC-protected SPI transfers,
so corrupted transfers are detected in software rather than passed
silently to the motors. We also enlarged the transmit and receive
buffers and added a cooling fan to prevent CPU thermal throttling from
disturbing the control timing. This configuration is used
for all reported hardware runs.

\subsubsection{I/O timing and actuation delay}
\label{subsubsec:timing}
The MCB runs policy inference at \SI{50}{Hz} and motor I/O at
\SI{200}{Hz}, and one command--feedback exchange with all motors completes
within \SI{4.6}{ms} (99th percentile) of each \SI{5}{ms} I/O cycle.
Communication with all motors therefore fits within a single I/O cycle,
and commands are not deferred to the next one. We estimate the actuation delay in two complementary ways, both with
the robot suspended and with timestamps taken on the MCB, which
excludes the wireless link to the host. (i)~\textit{Step response:} we apply \SI{0.1}{rad} step
commands to individual leg joints and measure the time from command
receipt to the first observed change in joint position, which yields a
median of about \SI{13}{ms} over 5 steps. Command receipt is taken from
the firmware's microsecond clock, and each onset is interpolated between
the \SI{5}{ms} telemetry samples, so single steps resolve to about
$\pm$\SI{2.5}{ms}. (ii)~\textit{Comparison with simulation:} we
drive each leg joint through a \SI{1}{Hz}, $\pm0.2$~rad sinusoid and
replay the same commands with the same PD gains in MuJoCo. The hardware
lag exceeds the simulated lag by a median of \SI{14.3}{ms}
(interquartile range \SIrange{11.8}{15.7}{ms}) across the 12 leg joints.
Both methods thus agree that a command takes about \SIrange{13}{14}{ms} to move a joint, and this
delay is similar across the joints. We therefore randomize the actuation
delay in training over a single range of \SIrange{0}{25}{ms} for all
joints (Table~\ref{tab:asimov_amp_noise_dr}), which covers the measured
delay with margin.

\subsection{Policy Training and Domain Randomization}
\label{subsec:simulation_training}
We train with an adversarial motion prior (AMP)~\cite{peng2021amp} to
avoid extensive hand-tuning of gait rewards for a newly built humanoid,
and set the domain randomization ranges to cover only the residual
uncertainty left after measuring the system.

\subsubsection{Training task and observations}
The policy is trained with PPO~\cite{schulman2017ppo} in Isaac
Lab~\cite{isaaclab} on one NVIDIA RTX PRO 6000 Blackwell GPU using 16,384
parallel environments. We set the simulation time step to \SI{0.005}{s} with a control
decimation of 4. This matches the hardware's \SI{200}{Hz} motor I/O and
\SI{50}{Hz} policy rate.
The actor and critic are MLPs with hidden layers $[512, 256, 128]$.
The policy controls the 23 leg, waist, and arm joints, and the two neck
joints are held at their default pose.
During training, the critic additionally receives privileged
information~\cite{pinto2017asymmetric}: base linear velocity, foot
height and air time, contact states, and contact forces.

The actor uses the deployable
78-dimensional observation
\begin{equation}
\mathbf{o}_t=[\boldsymbol{\omega}^{b}_t,\mathbf{g}^{b}_t,
\mathbf{c}_t,\mathbf{q}_t-\mathbf{q}_0,
\dot{\mathbf{q}}_t,\mathbf{a}_{t-1}],
\label{eq:observation}
\end{equation}
\tightpar
where $\boldsymbol{\omega}^{b}_t$ is the body-frame angular velocity,
$\mathbf{g}^{b}_t$ the projected gravity, $\mathbf{c}_t=[v_x,v_y,\omega_z]$
the planar-velocity and yaw-rate command, $\mathbf{q}_t-\mathbf{q}_0$ the
joint positions relative to the default pose $\mathbf{q}_0$,
$\dot{\mathbf{q}}_t$ the joint velocities, and $\mathbf{a}_{t-1}$ the
previous action. The
training command ranges are $v_x\in[-0.6,0.8]$ and
$v_y\in[-0.5,0.5]$~m/s, and
$\omega_z\in[-0.8,0.8]$~rad/s. Base linear velocity is excluded
from the actor because it is not available from the IMU without drift-prone integration~\cite{gu2024humanoidgym}.

\tightpar
We choose a standing pose with slightly bent knees and a flat sole. In
this pose, the static zero-moment point (ZMP)
criterion~\cite{vukobratovic2004zmp} is satisfied with the ZMP near the
center of the foot. This leaves a large margin against pushes in either
direction~\cite{hof2005condition}, while the bent knees can absorb impacts.

\subsubsection{Motion prior and rewards}
\label{subsubsec:motion_prior}
\begin{figure}[t]
    \centering
    \definecolor{figviolet}{RGB}{103,65,217}%
    \definecolor{figbrown}{RGB}{132,99,88}%
    \definecolor{figgray}{RGB}{85,85,85}%
    \definecolor{figblue}{RGB}{16,86,177}%
    \definecolor{figred}{RGB}{234,33,39}%
    \begin{overpic}[width=\columnwidth]{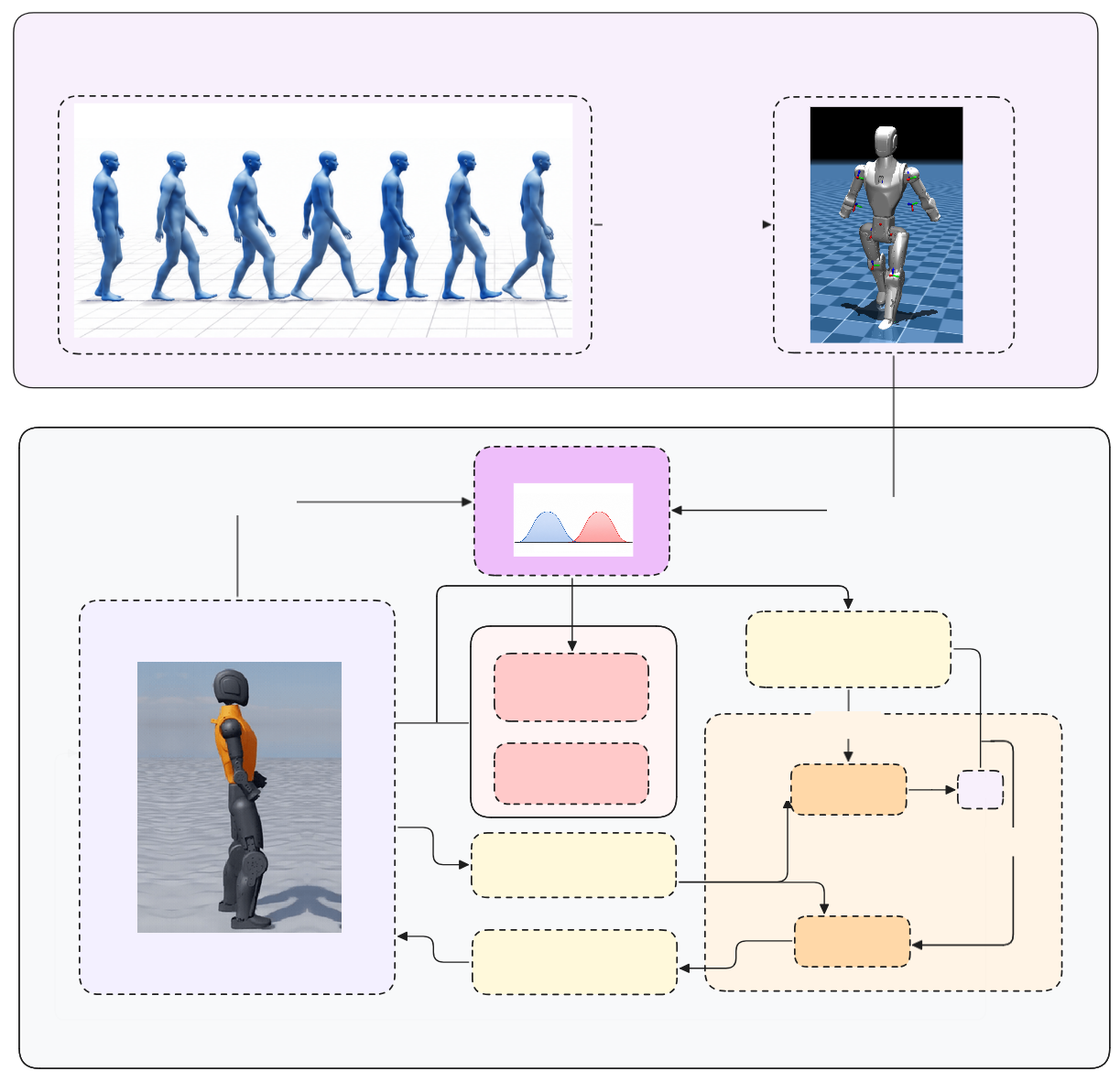}
        \fontfamily{phv}\fontsize{8}{9.6}\selectfont
        \newcommand{\figlbl}[1]{\scalebox{0.62}{#1}}%
        \newcommand{\figttl}[1]{\scalebox{0.78}{#1}}%
        \put(3.92,93.21){\makebox(0,0)[l]{\figttl{Motion Reference data generation}}}
        \put(29.11,86.14){\makebox(0,0)[c]{\figlbl{``A person walks forward with mild turns''}}}
        \put(61.00,80.20){\makebox(0,0)[c]{\figlbl{\shortstack{Motion\\Retargeting}}}}
        \put(3.35,55.76){\makebox(0,0)[l]{\figttl{AMP training pipeline}}}
        \put(51.10,54.91){\makebox(0,0)[c]{\figlbl{Discriminator}}}
        \put(47.90,47.40){\makebox(0,0)[c]{\scalebox{0.36}{\color{figblue}reference}}}
        \put(54.50,47.40){\makebox(0,0)[c]{\scalebox{0.36}{\color{figred}robot motion}}}
        \put(21.42,51.96){\makebox(0,0)[c]{\figlbl{Robot Motion}}}
        \put(79.56,51.23){\makebox(0,0)[c]{\figlbl{Reference data}}}
        \put(21.59,40.76){\makebox(0,0)[c]{\figlbl{\color{figviolet}Simulation Environment}}}
        \put(76.21,38.72){\makebox(0,0)[c]{\figlbl{Return $\hat{R}_t$}}}
        \put(75.67,32.05){\makebox(0,0)[c]{\figlbl{update}}}
        \put(64.35,30.38){\makebox(0,0)[l]{\figlbl{\color{figbrown}PPO agent}}}
        \put(50.80,35.36){\makebox(0,0)[c]{\scalebox{0.56}{\shortstack{Style Rewards\\$r_t^{S}$}}}}
        \put(70.20,26.08){\makebox(0,0)[r]{\figlbl{\color{figgray}$\mathcal{O}\in\mathbb{R}^{93}$}}}
        \put(75.72,26.29){\makebox(0,0)[c]{\figlbl{Critic}}}
        \put(87.57,26.29){\makebox(0,0)[c]{\figlbl{$V_t$}}}
        \put(90.43,21.63){\makebox(0,0)[c]{\figlbl{update}}}
        \put(50.80,27.60){\makebox(0,0)[c]{\scalebox{0.56}{\shortstack{Task Rewards\\$r_t^{G}$}}}}
        \put(51.35,19.46){\makebox(0,0)[c]{\figlbl{Observation $o_t$}}}
        \put(64.76,15.47){\makebox(0,0)[l]{\figlbl{\color{figgray}$\mathcal{O}\in\mathbb{R}^{78}$}}}
        \put(76.04,12.80){\makebox(0,0)[c]{\figlbl{Actor}}}
        \put(49.63,11.61){\makebox(0,0)[c]{\figlbl{Action $a_t$}}}
        \put(51.02,9.57){\makebox(0,0)[c]{\figlbl{\color{figgray}$\mathcal{A}\in\mathbb{R}^{23}$}}}
    \end{overpic}
    \caption{Human-motion generation, retargeting, and AMP training
    pipeline. The discriminator compares retargeted and policy-generated
    joint transitions.}
    \label{fig:amp_training_pipeline}
\end{figure}

We use Kimodo~\cite{kimodo2026} to generate a \SI{49}{s} SMPL-X
sequence (2,472 frames at \SI{50}{fps}) of natural forward walking at
about \SI{0.35}{m/s}, standing, transitions, and gentle turns, and
retarget it to \robotname{} with GMR~\cite{araujo2025gmr} as the AMP
reference. We add its left--right mirror as a second clip so that the
discriminator does not reward side biases of a single recording. Sideways and backward walking are learned from the command task
rather than from the reference set. A discriminator~\cite{peng2021amp} compares
consecutive joint position--velocity transitions from the reference
with those generated by the policy, and its output defines a style
reward $r_t^S$ that regularizes the gait without frame-by-frame
tracking (Fig.~\ref{fig:amp_training_pipeline}).

\begin{table}[t]
\caption{Domain randomization and observation noise in training.
IMU observation delays are sampled once per episode in whole policy
steps (\SI{20}{ms}).}
\label{tab:asimov_amp_noise_dr}
\centering
\footnotesize
\renewcommand{\arraystretch}{1.1}
\begin{tabular}{@{}ll@{}}
\toprule
Parameter & Range \\
\midrule
Joint position noise (rad) & $\pm0.01$ \\
Joint velocity noise (rad/s) & $\pm0.5$ \\
Angular velocity noise (rad/s) & $\pm0.01$ \\
Projected gravity noise & $\pm0.02$ \\
Angular velocity delay (ms) & $\{0,20\}$ \\
Projected gravity delay (ms) & $\{0,20,40\}$ \\
Action delay (ms) & $[0,25]$ \\
PD gains $K_p$, $K_d$ & $\pm20\%$ \\
Joint-zero offset (rad) & $\pm0.02$ \\
Foot friction & $[0.8,1.2]$ \\
Torso CoM offset (m) & $x$: $[0,0.05]$, $z$: $[0.03,0.07]$ \\
Init.\ joint position (rad) & $\pm0.5$ \\
Init.\ joint velocity (rad/s) & $\pm0.5$ \\
Init.\ base position (m) & $xy$: $\pm0.5$ \\
Init.\ base orientation (rad) & R: $\pm0.1$, P: $\pm0.15$, Y: $\pm3.14$ \\
Init.\ base ang.\ vel.\ (rad/s) & R: $\pm0.3$, P: $\pm0.5$ \\
Push interval (s) & $[1,3]$ \\
Push lin.\ vel.\ (m/s) & $xy$: $\pm0.5$, $z$: $\pm0.3$ \\
Push ang.\ vel.\ (rad/s) & RP: $\pm0.4$, Y: $\pm0.5$ \\
\bottomrule
\end{tabular}
\end{table}

The task reward $r_t^G$ combines linear- and yaw-velocity tracking with upright posture, swing timing, and penalties for
foot slip, unsafe contact, excessive joint motion, and abrupt actions.
The policy optimizes
\begin{equation}
r_t=w_G\,r_t^G+w_S\,r_t^S,
\label{eq:reward_decomposition}
\end{equation}
where $w_G$ and $w_S$ weight the task and style terms. We use
$w_G=0.7$ and $w_S=0.09$, so velocity tracking dominates and the prior
acts as a gait regularizer rather than a tracking objective. When the sum of
the planar command magnitude and the absolute yaw-rate command is at
most $0.1$, $r_t^S$ is set to zero and a joint-deviation penalty applies
to hold the robot in its default standing pose $\mathbf{q}_0$.

\subsubsection{Actuator and timing model}
\label{subsec:sim2real}
\tightpar
We use Isaac Lab's \texttt{DelayedPDActuator}~\cite{isaaclabactuators},
which computes joint-space PD effort every \SI{5}{ms} like the motor I/O and delays position targets by the randomized actuation
delay (Sec.~\ref{subsubsec:timing}).
The ankle joints instead use a subclass with the same delay whose gains follow the linkage at every step,
$K_j=J^{\mathsf T}K_mJ$ and $D_j=J^{\mathsf T}D_mJ$, from the fixed
motor gains (Sec.~\ref{subsec:ankle}).

The PD gains are tuned to hold the nominal standing pose without policy input
while avoiding unnecessarily high stiffness, with higher values for more
heavily loaded joints.
We cap the simulated effort at about $1.2$ times the rated motor torque
rather than the peak torque, so that the policy does not rely on output
the motors can sustain only briefly.

\subsubsection{Domain randomization for residual uncertainty}
\tightpar
Table~\ref{tab:asimov_amp_noise_dr} lists the randomization ranges.
Observation noise bounds follow the IMU specifications and motor
encoder error, and the action delay covers the measured actuation delay
(Sec.~\ref{subsubsec:timing}). Gains, joint-zero offsets, foot
friction, and torso center of mass cover residual actuation,
calibration, contact, and mass-distribution uncertainty, and the torso
offset is biased forward and upward to represent upper-body hardware.
Training also uses mildly uneven cobblestone terrain, push-like
base-velocity perturbations, and varied initial states to encourage robust
gaits and broaden the recovery conditions.

\section{Experiments}

\subsection{Effect of Ankle Transmission Modeling}
\label{subsec:ankle_exp}

\begin{figure}[t]
    \centering
    \includegraphics[width=\columnwidth]{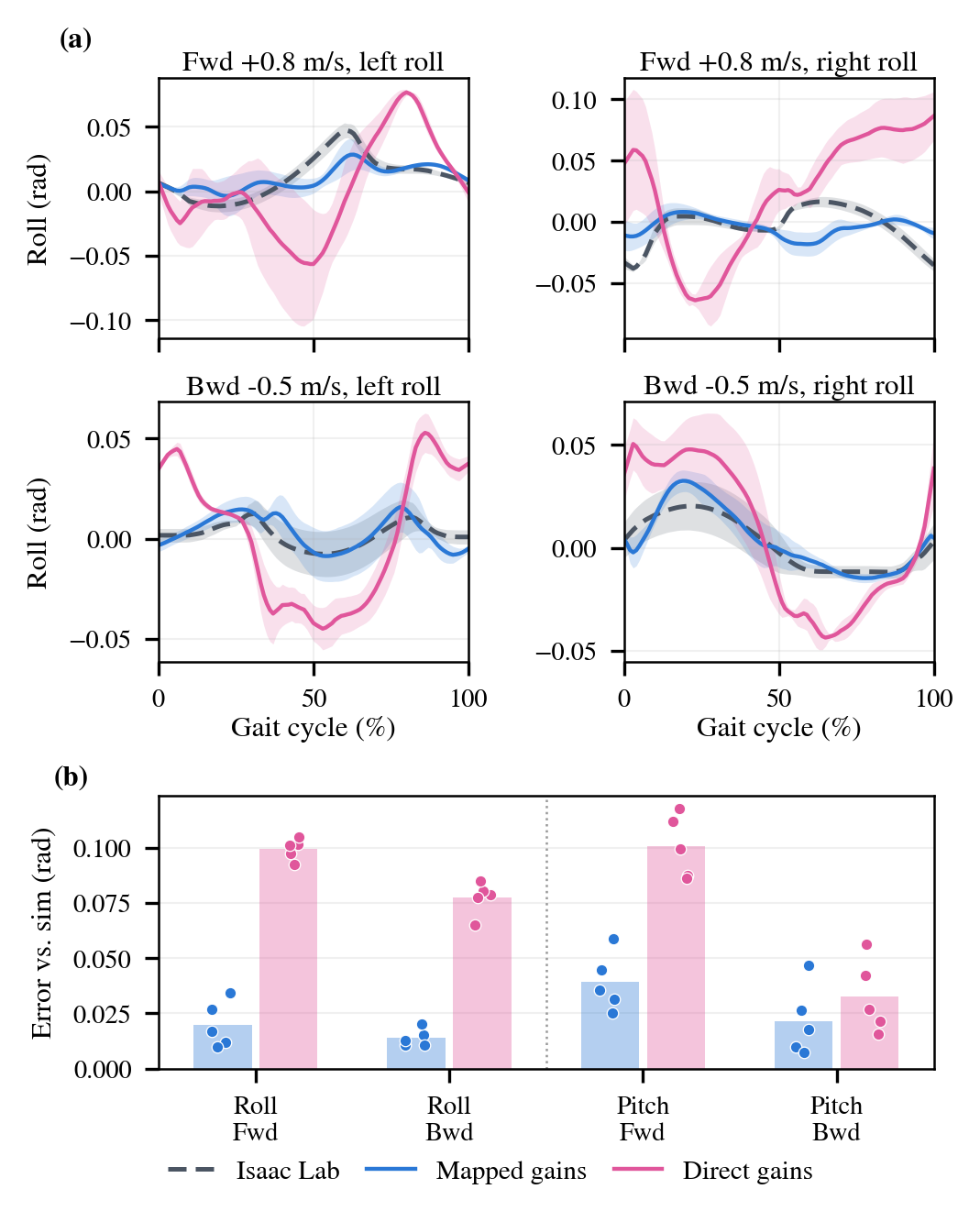}
    \caption{Ankle errors with transmission-aware (mapped) vs.\ direct
    motor gains. (a)~Gait-cycle-averaged ankle roll (mean $\pm1$ SD across
    clips) in forward ($+0.8$~m/s) and backward ($-0.5$~m/s) walking.
    (b)~Per-trial roll and pitch excursion error relative to Isaac Lab, averaged over
    both ankles (dots: clips; bars: means). Mapped gains reduce the
    roll error $5.0$--$5.6\times$ and the pitch error
    $1.5$--$2.6\times$.}
    \label{fig:ankle_gain_comparison}
\end{figure}

To quantify how much the ankle transmission modeling contributes to
the sim-to-real gap, we deploy the same locomotion policy with the same
velocity commands under two ankle-motor PD settings:
(i)~\textit{mapped gains}, the equal motor gains that
Eq.~\eqref{eq:ankle_realizable_gains} gives for the simulated pitch and
roll gains (Sec.~\ref{subsec:ankle}), and (ii)~\textit{direct gains},
which copy the simulated pitch and roll gains onto Motors A and B. We
then compare the resulting ankle trajectories with simulation.

For each condition, we command steps from rest to forward
($+0.8$~m/s) or backward ($-0.5$~m/s) walking, and analyze five clips per condition and direction. The Isaac Lab
reference is the same step test run with five random seeds.
Fig.~\ref{fig:ankle_gain_comparison}(a) shows the ankle roll over one
gait cycle. To obtain it, we cut the walking after the first second
into strides at the same hip-pitch phase, rescale each stride to
0--100\% of the gait cycle, and average the strides within each clip. We compare each clip with
simulation using two metrics: the \textit{excursion error}, the
difference between the per-stride ankle roll range (maximum minus
minimum) on hardware and in simulation, and the \textit{gait-cycle
RMSE}, the deviation of the averaged roll profile from the simulated
one.

With mapped gains, the hardware ankle roll closely follows simulation
(Fig.~\ref{fig:ankle_gain_comparison}a). The roll excursion error is
$0.0200$~rad forward and $0.0139$~rad backward, against $0.0995$ and
$0.0773$~rad with direct gains, a $5.0\times$ and $5.6\times$ reduction
(Fig.~\ref{fig:ankle_gain_comparison}b). The gait-cycle RMSE also
drops, from $0.055$ to $0.015$~rad forward and from $0.029$ to
$0.009$~rad backward.

Ankle pitch is less affected (excursion error $0.039$ vs.\
$0.101$~rad forward, $0.022$ vs.\ $0.033$~rad backward, a $2.6\times$
and $1.5\times$ reduction).
The joint impedance $K_j=T_0^{\mathsf T}K_mT_0$
(Sec.~\ref{subsec:ankle}) explains this asymmetry: direct gains make
both joints stiffer, but they also add a pitch--roll cross
term that is about $1.8$ times the resulting roll stiffness and only
$0.3$ times the pitch stiffness. Pitch motion therefore drives roll,
while pitch itself is still tracked.

\subsection{Effect of Domain Randomization Breadth}
\label{subsec:dr_breadth_exp}

\begin{table}[t]
\caption{Randomization ranges that differ between our hardware-informed
DR and the broad-DR baseline. We train three seeds (42, 43, 44) per setting
with 16{,}384 parallel environments; all other training settings are
identical.}
\label{tab:dr_breadth}
\centering
\footnotesize
\renewcommand{\arraystretch}{1.1}
\begin{tabular}{@{}lll@{}}
\toprule
Parameter & Ours & Broad DR \\
\midrule
Action delay (ms) & $[0,25]$ & $[0,40]$ \\
Torso CoM offset $x$ (m) & $[0,0.05]$ & $[-0.025,0.075]$ \\
Torso CoM offset $y$ (m) & $0$ & $\pm0.03$ \\
Torso CoM offset $z$ (m) & $[0.03,0.07]$ & $[0,0.1]$ \\
Torso added mass (kg) & none & $[-1,3]$ \\
Foot friction & $[0.8,1.2]$ & $[0.3,1.6]$ \\
Foot restitution & $0$ & $[0,0.2]$ \\
PD gains $K_p$, $K_d$ & $\pm20\%$ & $\pm25\%$ \\
Joint-zero offset (rad) & $\pm0.02$ & $\pm0.05$ \\
\bottomrule
\end{tabular}
\end{table}

\begin{table}[t]
\caption{Hardware-informed vs.\ broad DR in MuJoCo at 13\,ms actuation delay. Mean$\pm$SD across 3 training seeds.}
\label{tab:dr_breadth_metrics}
\centering\footnotesize
\renewcommand{\arraystretch}{1.1}
\begin{tabular}{@{}lcc@{}}
\toprule
Metric & Ours & Broad DR \\
\midrule
Linear-velocity RMSE (m/s) & \textbf{0.170$\pm$0.004} & 0.187$\pm$0.010 \\
Yaw-rate RMSE (rad/s) & 0.296$\pm$0.093 & 0.403$\pm$0.238 \\
Base roll variation (rad) & \textbf{0.0165$\pm$0.0007} & 0.0213$\pm$0.0018 \\
Base pitch variation (rad) & 0.0081$\pm$0.0014 & 0.0089$\pm$0.0022 \\
Peak leg torque (N\,m) & 52.8$\pm$2.2 & 54.8$\pm$1.4 \\
\bottomrule
\multicolumn{3}{@{}l}{\scriptsize Roll/pitch variation: SD about each segment's mean posture; posture}\\
\multicolumn{3}{@{}l}{\scriptsize and torque rows use the $v_x$/$v_y$ commands only.}\\
\multicolumn{3}{@{}l}{\scriptsize Bold: every seed of one setting is better than every seed of the other.}
\end{tabular}
\end{table}

A common alternative way to close the sim-to-real gap without
measuring the hardware precisely is to randomize broadly enough to cover
the unknown mismatch. To test whether the narrow ranges of
Table~\ref{tab:asimov_amp_noise_dr} cost robustness or accuracy, we
train a \textit{broad-DR} baseline that widens or adds physical
randomizations (Table~\ref{tab:dr_breadth}) while keeping the rest of
the training setup unchanged. Because individual training runs vary,
we train three seeds per setting and report the mean and standard
deviation across seeds. We select the broad friction, restitution, torso-mass, and torso-CoM
ranges within those of public humanoid training
configurations~\cite{unitree2026rlgym,wang2025boostergym}, so they are not unrealistically extreme.

We evaluate all six policies in MuJoCo with PD at \SI{200}{Hz} and the
measured \SI{13}{ms} actuation delay. The tests include a fixed sequence of forward, backward, lateral, and
turning commands (6~s each) with the training observation noise, over
5 noise seeds. Table~\ref{tab:dr_breadth_metrics} reports the velocity
tracking error, posture variation, and peak leg torque.

The results show that broad DR tracks linear velocity slightly worse
than ours, raising the linear-velocity RMSE from $0.170$ to $0.187$~m/s
with every broad-DR seed above every hardware-informed seed, and walks
with \SI{29}{\percent} more base roll variation ($0.0213$ vs.\
$0.0165$~rad). Its mean yaw-rate error is also
higher ($0.403$ vs.\ $0.296$~rad/s), while pitch variation and peak leg
torque are similar.
We also evaluate tracking under larger perturbations:
(i)~actuation delays from 0 to \SI{60}{ms}, (ii)~torso payloads from $-1$
to $+4$~kg, and (iii)~PD-gain errors from $0.7$ to $1.3\times$.
Averaged over seeds, the hardware-informed DR policies track both linear velocity and yaw rate
more accurately than broad DR at every payload and gain error, and at
every delay.
Randomizing more broadly than the hardware requires therefore costs
tracking accuracy and posture stability, without improving robustness
to the perturbations we tested.

\subsection{Sim-to-Real Evaluation}

\begin{figure}[t]
    \centering
    \includegraphics[width=\columnwidth]{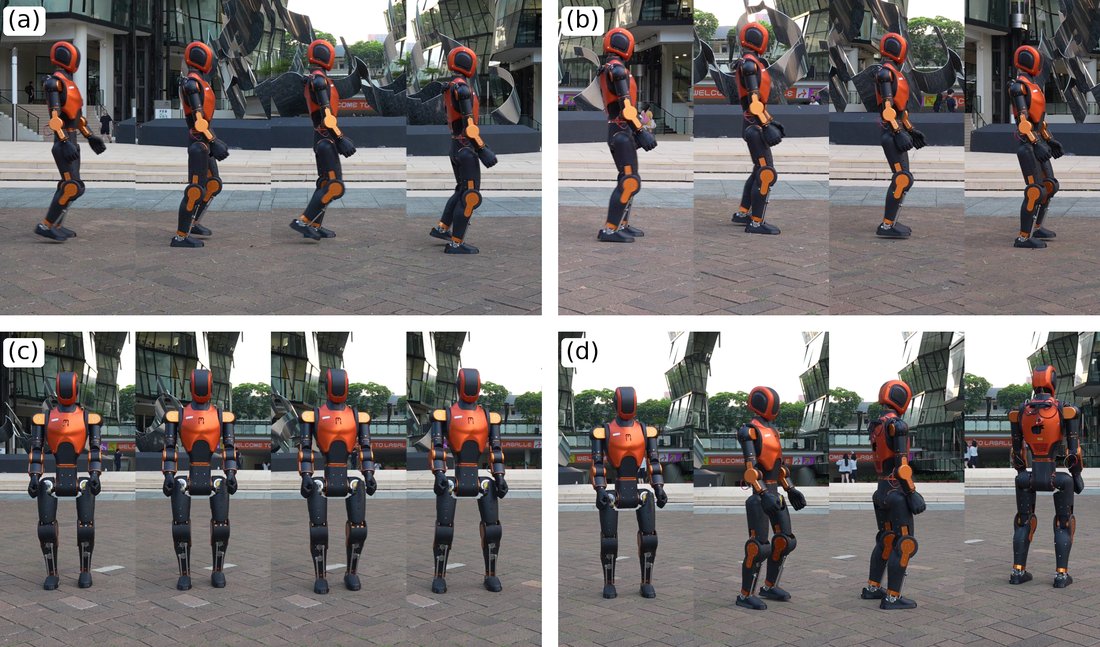}
    \caption{Omnidirectional walking on \robotname{} outdoors. (a)~Forward walking.
    (b)~Backward walking. (c)~Sideways walking. (d)~Yaw rotation.}
    \label{fig:omnidirectional_walking}
\end{figure}

\textit{Omnidirectional walking.}
We deploy the trained policy on the MCB after ONNX export.
Figure~\ref{fig:omnidirectional_walking} shows representative hardware
sequences of forward, backward, lateral, and turning locomotion under
remote velocity commands.

We compare simulation and hardware for four velocity commands of
\SI{8}{s} each: forward and backward at $v_x^{\mathrm{cmd}}=\pm0.4$~m/s
and left and right at $v_y^{\mathrm{cmd}}=\pm0.4$~m/s. Each command
starts from standing, as a separate clip on hardware and as a step test
of the same policy in Isaac Lab.

\tightpar
We estimate the robot's motion from an Intel RealSense D435i camera
mounted on the robot's pelvis, using frame-to-frame point-to-plane ICP
odometry on the depth stream. For both, we estimate $v_x$ and $v_y$ in the robot's heading frame and
low-pass filter them at \SI{0.7}{Hz}, below the lateral sway of the
stepping gait. All RMSEs are computed on the filtered velocities.

\begin{figure}[t]
    \centering
    \includegraphics[width=0.90\columnwidth]{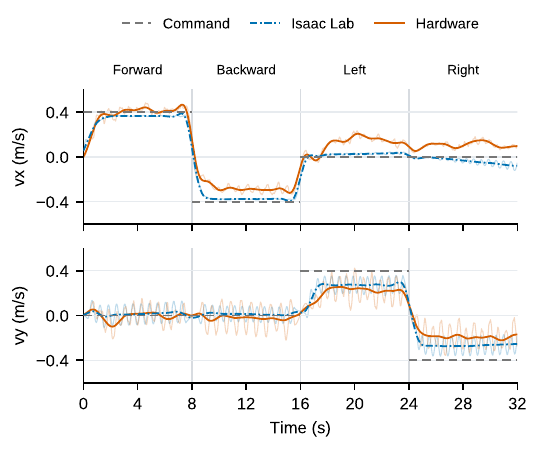}
    \caption{Sim-to-Real comparison: planar velocities for forward,
    backward, left and right commands at \SI{0.4}{m/s} (\SI{8}{s} each),
    each executed from standing and joined into one sequence. Dashed gray:
    commanded velocity; dash-dotted blue: Isaac Lab step tests; solid
    orange: hardware, from depth-only point-to-plane ICP odometry. Bold
    curves are low-pass filtered at \SI{0.7}{Hz} after joining; faint
    curves show the unfiltered velocities. Both traces are interpolated
    within \SI{0.4}{s} of interval boundaries.}
    \label{fig:sim2real_velocity_comparison}
\end{figure}

Fig.~\ref{fig:sim2real_velocity_comparison} compares the commanded
velocities with the responses in Isaac Lab and on hardware for one
sequence of recorded clips. The RMSE between the hardware and simulated velocities
is $0.106$~m/s in the sagittal direction and $0.054$~m/s in the lateral
direction. Since the policy observes neither its base
linear velocity nor any history beyond its previous action, this
agreement indicates that the robot's velocity response is close to
that of the training simulation.

\subsection{Robustness to Perturbations, Surfaces, and Upper-Body Motion}
\label{subsec:robustness}

\begin{figure}[tbp]
    \centering
    \includegraphics[width=\columnwidth]{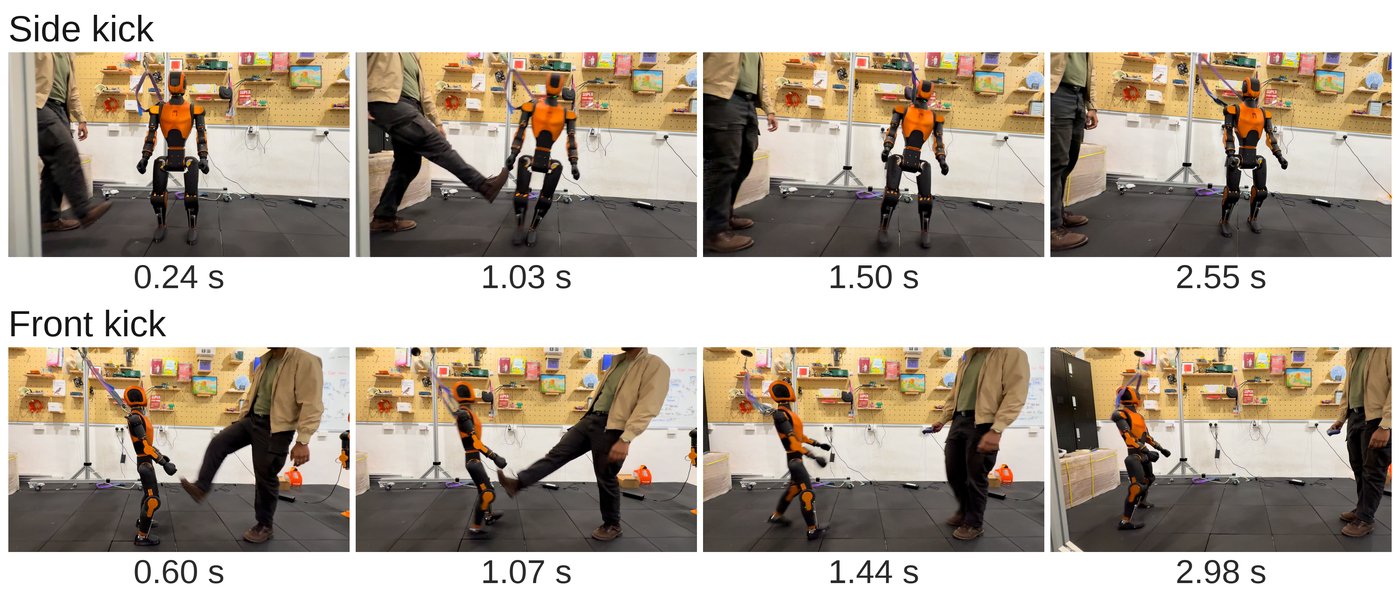}
    \par\vspace{4pt}
    \begin{minipage}[t]{0.235\columnwidth}
        \centering
        \includegraphics[trim=24bp 0bp 24bp 0bp,clip,width=\linewidth]{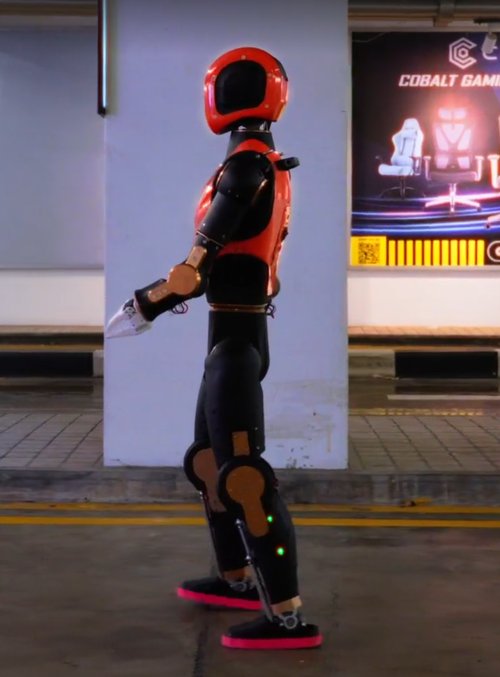}
        \par\vspace{2pt}{\scriptsize (a) Tile}
    \end{minipage}\hfill
    \begin{minipage}[t]{0.235\columnwidth}
        \centering
        \includegraphics[trim=76.5bp 0bp 76.5bp 0bp,clip,width=\linewidth]{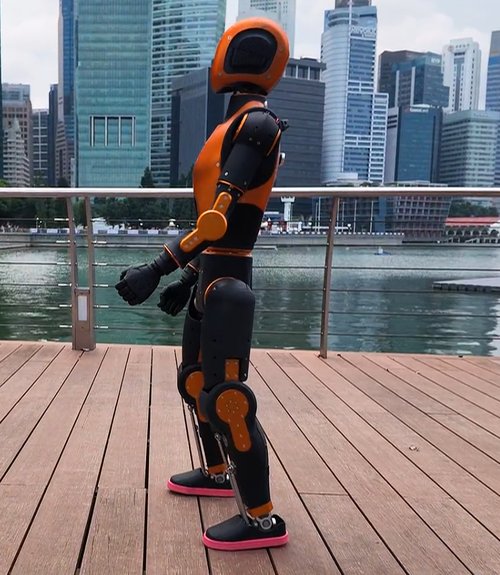}
        \par\vspace{2pt}{\scriptsize (b) Wood}
    \end{minipage}\hfill
    \begin{minipage}[t]{0.235\columnwidth}
        \centering
        \includegraphics[trim=0bp 9bp 0bp 9bp,clip,width=\linewidth]{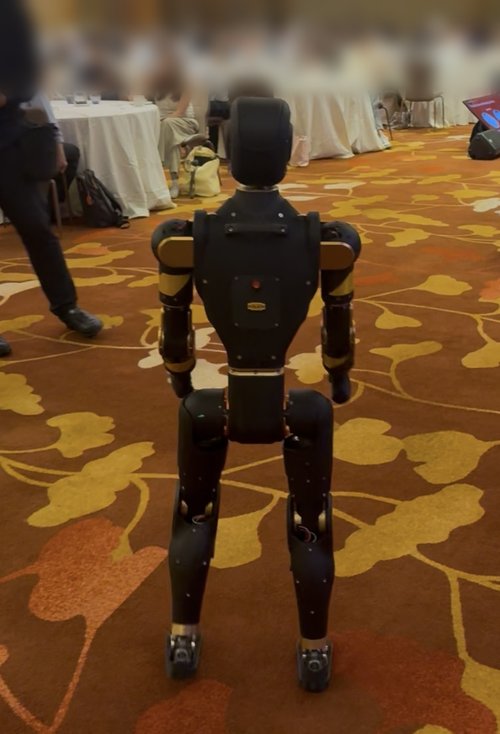}
        \par\vspace{2pt}{\scriptsize (c) Carpet}
    \end{minipage}\hfill
    \begin{minipage}[t]{0.235\columnwidth}
        \centering
        \includegraphics[width=\linewidth]{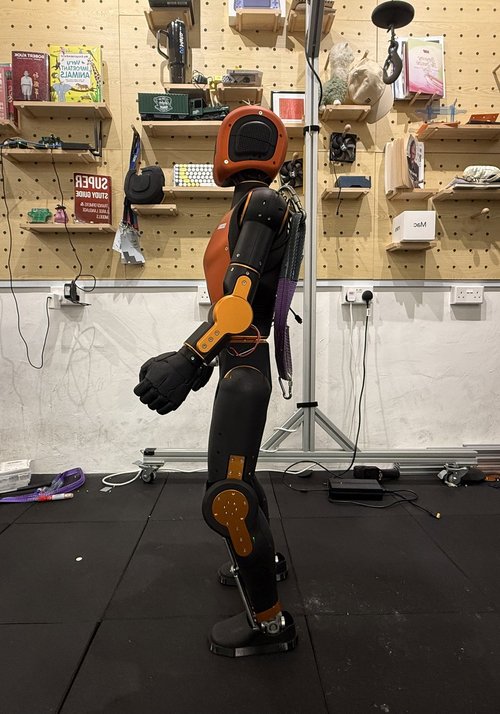}
        \par\vspace{2pt}{\scriptsize (d) Rubber mat}
    \end{minipage}
    \caption{Robustness on hardware. Top: side- and front-kick
    sequences, with labels showing elapsed time from the start of each
    recording. Bottom: forward walking on (a) tile, (b) wood,
    (c) carpet, and (d) a rubber mat.}
    \label{fig:robustness}
\end{figure}

For external perturbations, we apply five side kicks and five front
kicks, and Fig.~\ref{fig:robustness} (top) shows a representative sequence
for each direction. The impacts displace the body and elicit
corrective posture and foot-placement responses. The robot remains
upright and recovers its balance in all ten trials (5/5 per
direction).

For surface variation tests, we command forward walking at
\SI{0.4}{m/s} on tile, wooden decking, carpet, and a rubber mat
(Fig.~\ref{fig:robustness}, bottom). The robot maintains balance and
forward locomotion on all four surfaces.

\textit{Upper-body teleoperation.} To further test the robustness of the
pipeline and its extension to basic loco-manipulation, we train a policy
variant that excludes the upper-body joints from its action space and
randomizes arm motion during training. At deployment, an operator
teleoperates the upper-body joints with a PICO4U headset, while the legs
follow velocity commands. The policy keeps the robot
walking and balanced while the arms move and while it carries a box
(Fig.~\ref{fig:teaser}d,~e).

\section{Discussion}
\label{sec:discussion}

\tightpar
Most commercial humanoids do not reveal some of their design choices,
such as the low-level firmware for the mechanical transmission and the
communication and sensor integration. Their reference training code is
built on top of these choices, so it may not carry over well to new
hardware. However, these hidden choices are important for sim-to-real
transfer, especially for groups that build their own humanoid hardware.
We therefore share our observations on what matters for sim-to-real
transfer when starting from bare hardware.

\textit{Reproduce virtual joints at the motor interface.} Closed-loop
mechanisms such as the parallel ankle are hard to simulate faithfully
(Sec.~\ref{subsec:rw_ankle}). An alternative is to
train with simplified serial virtual joints, and at deployment the
firmware must reproduce these joints in motor space. For a nonlinear linkage,
this mapping is non-trivial, since no single linear map describes the
transmission over its range of motion.
The geometric mapping can be handled with precomputed lookup tables, so
the firmware converts between joint and motor angles without online
iteration (Sec.~\ref{subsec:ankle}). For the gain impedance, it is suggested to
encode it in the virtual joints' PD gains in simulation, to prevent
sending motor signals outside of their PD loops, which might be
constrained by the system I/O frequency (Sec.~\ref{subsubsec:timing}).

\textit{Make sensor and timing errors predictable in hardware.}
Communication and sensing determine when commands reach the motors and
what state the policy observes, yet humanoids differ widely in how
these components are selected and integrated. A variable communication delay changes the
closed-loop dynamics the policy was trained with. Common setups
such as USB--CAN adapters add unpredictable latency, and a poorly
cooled compute board can throttle and disturb the control timing
(Sec.~\ref{subsubsec:can}). A bus with deterministic timing and a well-cooled
compute board keep the delay stable, so it can be measured on the robot
and modeled in simulation (Sec.~\ref{subsubsec:timing}). For the IMU, it is important to choose a
stable mounting position that adds no misalignment or shocks during
regular use (Sec.~\ref{subsubsec:imu}).

\textit{Use a motion prior to shape the gait.} On a newly built humanoid,
a natural gait might require extensive hand-tuning of gait rewards. In
our experience, a short retargeted human reference was enough to obtain
one through the AMP style reward, leaving the task reward to specify
only velocity tracking and safety terms (Sec.~\ref{subsubsec:motion_prior}).

\textit{Broad domain randomization might hurt task performance.} It is a
common way to cover an unknown hardware mismatch, but our evaluation
(Sec.~\ref{subsec:dr_breadth_exp}) shows that widening the ranges sacrifices the policy's
velocity tracking, so it is
better to randomize only the realistic uncertainty that cannot be
measured.

\section{Limitations}
\label{sec:limitations}

This work covers sim-to-real locomotion on flat and mildly uneven
terrain. We did not test the pipeline on rough terrain or on highly
dynamic motions such as running and dancing, which our current
actuators were not selected for. We also did not compare the motor-side
gain mapping with host-side feedforward ankle torques
(Sec.~\ref{subsec:rw_ankle}), since a delayed or dropped packet would
leave a stale torque on the motor and risk damaging the linkage.
Finally, some choices, such as delay modeling, are not individually
ablated on hardware. Future work will address these with upgraded
motors, a driver-side torque timeout, and hardware ablations.

\section{Conclusion}

We presented a from-scratch sim-to-real study of humanoid locomotion
on \robotname{}, open-source hardware with no manufacturer software
between the motors and the simulator. We made explicit the low-level
choices that commercial platforms usually make for their users, from
the ankle transmission to communication, sensing, and training.
Transmission-aware ankle gains reduced the ankle-roll excursion error
relative to simulation 5.0--5.6-fold compared with direct assignment,
and randomization bounded by hardware measurements tracked better than
broad randomization in simulation. The resulting policy tracked commanded velocities
on hardware close to simulation, recovered from kicks, and walked on
four surfaces, and a variant trained with randomized arm motion
supported VR upper-body teleoperation. We release the
training code so that groups bringing up their own humanoids can build
on these choices.

\end{document}